\documentclass[10pt,letterpaper]{article}
\usepackage[T1]{fontenc}
\usepackage{times}
\usepackage[letterpaper,hmargin=0.755in,top=0.84in,bottom=0.81in,headheight=14pt,headsep=14pt]{geometry}
\usepackage{amsmath,amssymb}
\usepackage{graphicx,booktabs,xcolor}
\usepackage[font=small,labelfont=bf,labelsep=period,skip=5pt]{caption}
\usepackage[round,authoryear]{natbib}
\usepackage{xurl}
\usepackage{microtype}
\definecolor{ink}{HTML}{24546E}
\usepackage[colorlinks=true,linkcolor=ink,citecolor=ink,urlcolor=ink]{hyperref}
\hypersetup{
  pdftitle={Reason, Complete, Verify: A Feedback-Driven Agent for One-to-Many Point Cloud Completion},
  pdfauthor={Guangshun Wei, Hong Yan, Long Ma, Yuanfeng Zhou},
  pdfsubject={Preprint on one-to-many point cloud completion},
  pdfkeywords={Point cloud completion, 3D vision, multimodal generation, verification}
}
\newcommand{\method}{RCV}
\newcommand{\methodheading}[1]{\subsection{#1}}
\newcommand{\para}[1]{\par\smallskip\noindent\textbf{#1}\enspace}
\newcommand{\email}[1]{\href{mailto:#1}{#1}}
\makeatletter
\def\ps@preprint{%
  \def\@oddhead{\small\textit{RCV for One-to-Many Point Cloud Completion}\hfil\textcolor{ink}{Preprint}}%
  \let\@evenhead\@oddhead
  \def\@oddfoot{\hfil\thepage\hfil}%
  \let\@evenfoot\@oddfoot}
\makeatother
\renewenvironment{abstract}{\noindent\textbf{Abstract.}\enspace}{\par}
\begin{document}
\twocolumn[{%
\begin{center}
{\large\bfseries\color{ink} PREPRINT\par}
\vspace{11pt}
{\LARGE\bfseries Reason, Complete, Verify: A Feedback-Driven Agent\\[3pt]
for One-to-Many Point Cloud Completion\par}
\vspace{15pt}
\begin{tabular*}{\textwidth}{@{\extracolsep{\fill}}cccc@{}}
\large Guangshun Wei & \large Hong Yan & \large Long Ma & \large Yuanfeng Zhou\\[3pt]
\small\email{guangshunwei@gmail.com} &
\small\email{hyan050677@gmail.com} &
\small\email{malong@sdu.edu.cn} &
\small\email{yfzhou@sdu.edu.cn}
\end{tabular*}\par
\vspace{7pt}
{\normalsize Shandong University, China\par}
\vspace{16pt}
\begin{minipage}{0.92\textwidth}
\begin{abstract}
A partial point cloud can be consistent with several complete shapes, even across object categories. Most supervised completion methods return a single prediction, leaving other plausible interpretations of the scan unexplored. We present \emph{Reason, Complete, Verify} (\method), a feedback-driven agent that infers and verifies multiple completions from a single scan. For each hypothesis, \method{} describes how the missing parts attach to the observed surface and synthesizes an image of the complete object. We fine-tune the sparse structure generator of TRELLIS.2 to jointly condition on the partial point cloud, the description, and the image. \method{} verifies the structural plausibility of each candidate and its consistency with the input point cloud at multiple stages of generation. Guided by this feedback, \method{} identifies and corrects discrepancies throughout the generation process, producing structurally diverse completions that conform to the observed geometry. Experiments show that \method{} generally improves completion accuracy across the evaluated benchmarks.
\end{abstract}

\end{minipage}
\end{center}
\vspace{12pt}
}]
\thispagestyle{plain}
\raggedbottom
\begin{figure*}[t]
\centering
\includegraphics[width=\textwidth]{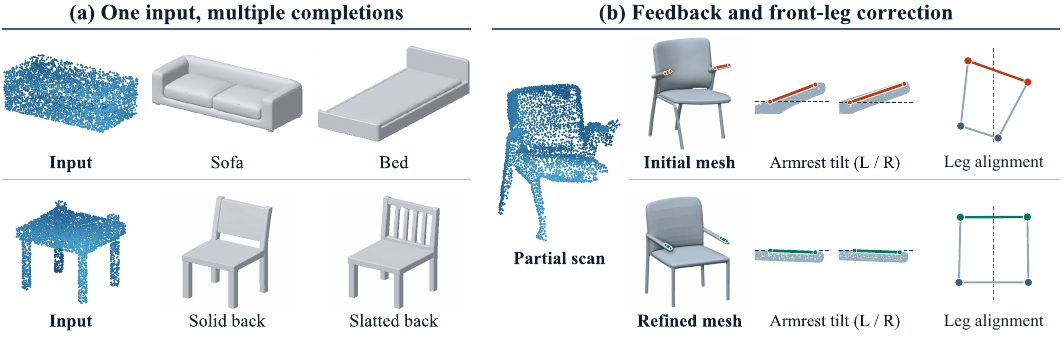}
\caption{\textbf{One-to-many completion and feedback.} Using a fine-tuned TRELLIS.2 model, \method{} generates distinct completions from the same scan (a) and corrects structural errors through feedback (b).}
\label{fig:teaser}
\end{figure*}

\section{Introduction}
\label{sec:intro}
Point cloud completion seeks to recover the full 3D shape of an object from a partial scan. In robotic grasping, for instance, the geometry of a surface hidden from the camera can determine where the gripper makes contact~\citep{tosc}. Because of occlusion and limited viewpoints, several shapes may be consistent with the same scan~\citep{multimodal,shadow}. In Fig.~\ref{fig:teaser}(a), the visible seat and legs of a chair constrain where the backrest can attach but reveal little about whether it consists of a solid panel or a row of slats. When less of the object is visible, even its category can be ambiguous. The low platform in the same figure could belong to either a sofa or a bed.

Most supervised methods predict a single shape for each partial point cloud~\citep{pcn,pointr,snowflakenet,fbnet}. Generative models can sample several completions per input~\citep{multimodal,pvd,shapeformer}, and a user can guide the choice of structure through a text prompt~\citep{p2m2}. Even a large set of samples may cover a narrow range of structures. For the chair in Fig.~\ref{fig:teaser}(a), a model might vary the spacing of the slats without ever proposing a solid backrest. Given only the scan, a completion method must infer both which parts admit alternative designs and which geometric relations those designs must preserve.

Several methods infer the missing geometry by first synthesizing an image of the complete object. GenPC~\citep{genpc} uses a depth projection of the scan to guide image synthesis and then reconstructs the object in 3D. LaS-Comp~\citep{lascomp} incorporates the observed geometry during generation and refines the transition between the observed and generated surfaces. In our setting, all candidates must fit the same scan, but each may require a different arrangement of parts. We therefore pair the point cloud with a description and an image for each hypothesis. The description specifies which parts are missing and how they relate to the visible parts, while the image conveys their shape and proportions.

An incorrect assumption about the missing parts can carry over from the description to the synthesized image and ultimately to the 3D shape. A chair may look plausible in the synthesized image even if its legs are farther apart than the scan permits. Conversely, a mesh can fit the visible parts closely and still have an implausibly tall backrest. Structural plausibility and agreement with the scan therefore require separate checks. Performing these checks on both the image and the mesh helps identify where an error first appears and which stage to revisit.

\begin{figure*}[t]
\centering
\includegraphics[width=\textwidth]{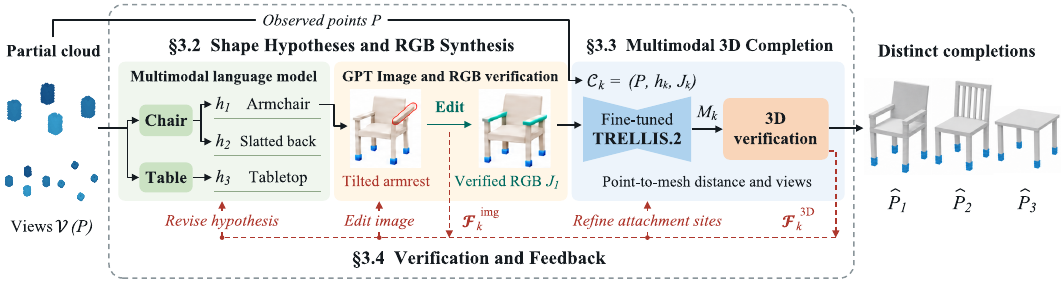}
\caption{\textbf{From one observation to several verified completions.} Four leg fragments from a PCN chair~\citep{pcn} give rise to two chair designs and a table. Each hypothesis $h_k$ conditions 3D generation together with its verified image $J_k$ and the common input $P$. The tilted armrest shown for $h_1$ illustrates how feedback corrects a simulated error in the synthesized image. Red arrows indicate which stages the agent can revisit.}
\label{fig:pipeline}
\end{figure*}

We introduce \emph{Reason, Complete, Verify} (\method{}), a feedback-driven agent for one-to-many point cloud completion. In Fig.~\ref{fig:pipeline}, \method{} infers two distinct chair designs and a table from the same four leg fragments. The agent renders the input point cloud from several viewpoints. A multimodal language model uses these views to infer plausible object categories and describe alternative arrangements of the missing parts. For each description, \method{} synthesizes an image of the complete object. A fine-tuned TRELLIS.2~\citep{trellis2} model then generates a 3D shape conditioned on the scan, the description, and the image. The agent verifies the image before reconstruction and the mesh afterward, revising each candidate independently.

\method{} achieves the lowest mean Chamfer distance on Redwood and under all three missing patterns on Omni-Comp. On ScanNet, it ranks first in mean unidirectional Chamfer distance from the scan to the reconstruction. In the one-to-many evaluation, \method{} most closely matches the reference set while achieving the largest mean pairwise distance between completions of the same input. On Omni-Comp, scan fitting and subsequent geometric revisions together reduce mean Chamfer distance by 20.0\% relative to the initial predictions.

\smallskip\noindent We make three contributions.\nopagebreak
\begin{itemize}
\setlength{\itemsep}{2pt}
\setlength{\parsep}{0pt}
\item We propose an agent that generates multiple completions of a single scan by inferring plausible object categories and alternative arrangements of the missing parts.
\item We fine-tune the sparse structure generator of TRELLIS.2 to combine point, text, and image features. At each proposed attachment site on the observed surface, we increase attention to the words that describe how the missing part connects to the object.
\item We check each image and mesh for structural plausibility and consistency with the scan. These checks determine whether the agent revises the part description, edits the image, or adjusts the 3D constraints for that candidate.
\end{itemize}

\section{Related Work}
\label{sec:related}
\para{Learning to complete partial shapes.}
PCN~\citep{pcn} recovers a complete point set through coarse prediction followed by local refinement. PoinTr~\citep{pointr} models relations among groups of points with a geometry-aware transformer, and SnowflakeNet~\citep{snowflakenet} progressively splits points to recover fine structure. Training pairs typically provide a single target for the missing region. To capture the range of shapes consistent with an observation, \citet{multimodal} learn a conditional distribution over completions. Point-Voxel Diffusion (PVD)~\citep{pvd} samples missing points by conditional denoising, while ShapeFormer~\citep{shapeformer} predicts sequences of sparse volumetric codes. P2M2-Net~\citep{p2m2} lets users specify the semantics and structure of missing parts through text. In \method{}, the agent infers alternative descriptions from the scan and uses each description to check the resulting geometry.

\para{Completion with generative models.}
ComPC~\citep{compc} uses a pretrained 2D diffusion model to guide the optimization of a 3D Gaussian representation. GenPC~\citep{genpc} connects depth rendering, image synthesis, and 3D reconstruction. Its prompt study shows that changing the description of a chair can change the design of its missing base~\citep[Suppl., Sec.~E, Fig.~2]{genpc}. LaS-Comp~\citep{lascomp} preserves observed geometry in latent space and refines the transition to the generated surface. Axolotl3D~\citep{axolotl} accepts several forms of evidence, including points, images, and camera information. AnyCo~\citep{anyco} conditions the sparse structure generator of TRELLIS.2 on partial geometry with optional image guidance. In \method{}, the description of each missing part guides generation at its proposed attachment sites.

\para{Feedback in 3D reconstruction.}
RL-GAN-Net~\citep{rlgannet} learns to select a latent input to a generator given a partial point cloud. TOSC~\citep{tosc} uses a category label and a manipulation instruction to generate and refine candidates for grasping. PhysDec-Loop~\citep[Sec.~4.4]{physdec} revises a decomposition into primitives using geometric and physical feedback. AmodalMate~\citep{amodalmate} checks a reconstructed interface against a known mating part and tests the fit by trial assembly. We focus on the case in which several distinct structures remain plausible after fitting the scan. For each candidate, \method{} uses feedback on structural plausibility and agreement with the scan to decide which stage to revisit.

\section{Method}
\label{sec:method}
\methodheading{Overview}
\label{sec:overview}
Let $P=\{p_i\}_{i=1}^{N}\subset\mathbb R^3$ denote a partial point cloud of $N$ observed points. We seek plausible completions that agree with $P$ but may differ in part configuration or object category~\citep{multimodal}. For each of $K$ hypotheses, $h_k$ describes the missing parts and their spatial relations, $J_k$ denotes the corresponding verified RGB image, and $M_k$ denotes the reconstructed mesh. The output is a set of $K$ complete point clouds $\mathcal Y(P)=\{\widehat P_k\}_{k=1}^{K}$, one per hypothesis.

As shown in Fig.~\ref{fig:pipeline}, \method{} renders $P$ from multiple viewpoints. A multimodal language model analyzes the resulting views $\mathcal V(P)$ to infer plausible object categories and propose alternative descriptions $h_k$ of the missing structure. For each $h_k$, the agent synthesizes an image of the complete object and checks it against $h_k$ and the input views (Sec.~\ref{sec:hypotheses}). The point cloud, description, and verified image jointly condition the fine-tuned TRELLIS.2 model, which generates $M_k$ (Sec.~\ref{sec:generation}). The agent assesses structural plausibility from multiple views of $M_k$ and measures its fit to $P$ using point-to-mesh distances. Feedback from image and mesh verification guides revisions to the hypothesis, image, or 3D constraints (Sec.~\ref{sec:controller}). After verification, \method{} samples the surface of each mesh to obtain $\widehat P_k$.

\methodheading{Shape Hypotheses and RGB Synthesis}
\label{sec:evidence}
\label{sec:hypotheses}
We render the partial point cloud $P$ from $V$ viewpoints around its center~\citep{pointclip}, without first aligning it to a canonical orientation. We record which points project to each pixel so that image regions can be mapped back to the observed surface (Sec.~\ref{sec:generation}). The views provide complementary cues to the shape and spatial arrangement of the visible parts. For example, two legs that overlap in one view may be clearly separated in another. A multimodal language model examines the views $\mathcal V(P)$ jointly to infer which object categories are consistent with the observed geometry and what parts may be missing in each case. We ask the model to propose $K$ hypotheses. Each description $h_k$ specifies the missing parts, their shapes and proportions, and how they attach to the visible parts. In the one-to-many setting ($K=3$), the model also assigns each hypothesis a confidence score based on how well the proposed category and part arrangement explain the input views. In Fig.~\ref{fig:pipeline}, for example, the same four leg fragments suggest an armchair, a chair with a slatted back, or a table.

GPT Image~\citep{openai_gpt_image} synthesizes an RGB image of the complete object for each hypothesis, using $\mathcal V(P)$ as visual references and $h_k$ as the text prompt. The views guide the placement and proportions of the observed parts, while the description specifies the geometry to add. The agent checks the image against both inputs and requests edits when necessary (Sec.~\ref{sec:controller}). The original point cloud $P$, the description $h_k$, and the verified image $J_k$ form the input to the 3D generator,
\begin{equation}
\mathcal C_k=(P,h_k,J_k).
\label{eq:conditions}
\end{equation}

\begin{figure}[t]
\centering
\includegraphics[width=\columnwidth]{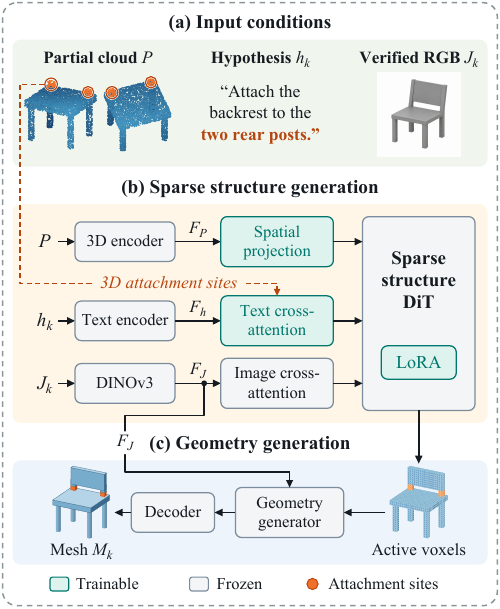}
\caption{\textbf{Conditioning 3D generation on a part connection.} (a) The orange circles mark the rear posts to which the backrest should attach. (b) Pixel-to-point correspondences locate the posts in 3D. Nearby voxels attend more strongly to the corresponding words in $h_k$. (c) The geometry generator uses the active voxels and image features $F_J$ to reconstruct the chair.}
\label{fig:rcv_conditioning}
\end{figure}

\methodheading{Multimodal 3D Completion}
\label{sec:generation}
The verified image $J_k$ depicts a complete object, but conditioning TRELLIS.2~\citep{trellis2} on this image alone leaves the 3D positions of the observed parts ambiguous. In Fig.~\ref{fig:rcv_conditioning}(a), for example, $J_k$ conveys the shape of the backrest, $P$ locates the rear posts, and $h_k$ specifies how the backrest attaches to them. We therefore fine-tune the sparse structure generator on all three inputs in Eq.~\eqref{eq:conditions}.

As shown in Fig.~\ref{fig:rcv_conditioning}(b), a 3D encoder extracts features $F_P$ from the voxelized point cloud. A learned projection adds $F_P$ to the latent features at corresponding grid locations in the diffusion transformer (DiT)~\citep{dit}. The original image cross-attention layers use DINOv3~\citep{dinov3} features $F_J$ from $J_k$. We add separate cross-attention layers~\citep{ldm} for text features $F_h$ from $h_k$. Near attachment sites located through pixel-to-point correspondences~\citep{openscene}, we increase attention to the words describing the connection.

We train only the spatial projection, text cross-attention layers, and DiT low-rank adaptation (LoRA) weights~\citep{lora}. To preserve the observed geometry across hypotheses, we augment the conditional flow matching loss $\mathcal L_{\mathrm{FM}}$~\citep{flowmatching,trellis2} with a local occupancy term weighted by $\lambda$,
\begin{equation}
\mathcal L=\mathcal L_{\mathrm{FM}}
-\frac{\lambda}{|\Omega_P|}
\sum_{v\in\Omega_P}
\log\!\left(\max_{u\in\mathcal N(v)}\hat{o}_u\right),
\label{eq:observed}
\end{equation}
where $\Omega_P$ contains the voxels occupied by $P$, $\mathcal N(v)$ includes $v$ and its neighbors, and $\hat{o}_u$ is the occupancy probability decoded from the estimated clean structure latent. Taking the maximum over $\mathcal N(v)$ allows small spatial offsets between the prediction and the scan. The occupancy term imposes no constraint outside these neighborhoods, leaving the missing geometry free to vary with $h_k$ and $J_k$.

Given $\mathcal C_k$, the fine-tuned generator predicts the active voxels. The frozen geometry generator uses $F_J$ to predict local shape features at these voxels (Fig.~\ref{fig:rcv_conditioning}(c)). We decode the features into a mesh $M_k$ for verification.

% Queue the wide Redwood table for the top of the experiments page.
% Two independent rankings per column. Means use the displayed object scores. Ties share a rank.
\begin{table*}[t]
\centering
\definecolor{rwPink}{HTML}{F9DADE}
\definecolor{rwCream}{HTML}{FFF0D7}
\setlength{\fboxsep}{0.48pt}
\newcommand{\rwFirst}[1]{\colorbox{rwPink}{\textbf{#1}}}
\newcommand{\rwSecond}[1]{\colorbox{rwCream}{#1}}
\caption[Quantitative comparisons on Redwood]{\textbf{Completion accuracy on Redwood}~\citep{redwood}. Each entry gives CD and approximate EMD ($\times 100$). We mark the \rwFirst{best} and \rwSecond{second-best} values separately for each metric, with ties sharing a rank. The last column reports the mean over ten objects.}
\label{tab:redwood}
\setlength{\tabcolsep}{2.65pt}
\renewcommand{\arraystretch}{1.07}
\small
\resizebox{\textwidth}{!}{%
\begin{tabular}{@{\hspace{2pt}}l|*{10}{c}|c@{\hspace{2pt}}}
\toprule
\textbf{CD}$\downarrow$\,/\,\textbf{EMD}$\downarrow$ & \textit{Table} & \shortstack{\textit{Office}\\\textit{chair}} & \shortstack{\textit{Outdoor}\\\textit{chair}} & \shortstack{\textit{Side}\\\textit{chair}} & \textit{Vase} & \shortstack{\textit{Office}\\\textit{bin}} & \textit{Scooter} & \textit{Tricycle} & \shortstack{\textit{Wheelie}\\\textit{bin}} & \textit{Couch} & \textit{Average} \\
\midrule
PCN & \rwSecond{0.92}/1.92 & 2.45/3.96 & \rwSecond{0.80}/1.58 & 3.09/5.70 & 3.40/5.66 & \rwSecond{2.42}/\rwSecond{3.35} & 3.19/5.39 & 3.21/5.66 & \rwFirst{1.41}/2.46 & \rwSecond{1.17}/\rwSecond{2.15} & 2.206/3.783 \\
PoinTr & 1.52/2.84 & 1.54/3.37 & \rwFirst{0.68}/\rwSecond{1.47} & 1.94/5.45 & 3.21/5.64 & 2.98/3.39 & \rwSecond{1.62}/4.25 & 2.73/4.99 & 2.13/3.81 & \rwFirst{1.15}/2.33 & 1.950/3.754 \\
SymmCompletion & 0.99/\rwSecond{1.89} & \rwSecond{1.37}/3.66 & 1.63/2.21 & 1.66/3.79 & \rwSecond{2.60}/4.39 & 3.14/3.67 & \rwFirst{1.19}/\rwSecond{3.13} & \rwFirst{1.33}/3.04 & 2.16/\rwSecond{2.28} & 1.70/\rwFirst{1.98} & \rwSecond{1.777}/\rwSecond{3.004} \\
GenPC & 1.75/3.41 & 2.68/4.06 & 1.30/1.96 & \rwFirst{1.27}/\rwFirst{1.87} & 3.50/5.39 & 4.01/5.26 & 3.28/4.98 & 1.89/\rwSecond{2.81} & 4.76/5.23 & 4.87/6.42 & 2.931/4.139 \\
LaS-Comp & 4.47/8.41 & 2.20/\rwSecond{3.30} & 1.47/1.69 & 2.89/3.49 & 3.18/\rwFirst{4.13} & 5.78/7.03 & 2.43/3.54 & 3.71/5.94 & 3.19/2.80 & 3.92/3.82 & 3.324/4.415 \\
\midrule
\method{} & \rwFirst{0.76}/\rwFirst{1.31} & \rwFirst{1.30}/\rwFirst{1.89} & 0.98/\rwFirst{1.43} & \rwSecond{1.56}/\rwSecond{2.02} & \rwFirst{2.47}/\rwSecond{4.19} & \rwFirst{2.20}/\rwFirst{3.18} & 1.66/\rwFirst{2.59} & \rwSecond{1.54}/\rwFirst{2.33} & \rwSecond{1.66}/\rwFirst{2.06} & 1.22/2.43 & \rwFirst{1.535}/\rwFirst{2.343} \\
\bottomrule
\end{tabular}%
}
\end{table*}

\methodheading{Verification and Feedback}
\label{sec:controller}
\method{} evaluates each candidate for structural plausibility and agreement with the partial scan $P$. Before 3D generation, the multimodal language model examines the synthesized RGB image alongside the input views $\mathcal V(P)$ and the description $h_k$. It checks whether the visible parts retain their shapes and relative positions and whether the image depicts the parts specified in $h_k$ with the expected shapes and spatial relations. The agent uses the verified image $J_k$ for 3D generation.

We align $M_k$ to $P$ by multi-start iterative closest point (ICP)~\citep{icp} with a similarity transform~\citep{umeyama1991} and Huber weights~\citep{huber}. We render the aligned mesh from the viewpoints used for $\mathcal V(P)$. The multimodal language model examines these views alongside $h_k$ and $\mathcal V(P)$ to assess part proportions and support relations. To measure geometric fit, we compute the distance $d_i=\min_{x\in M_k}\|p_i-x\|_2$ from each observed point to the aligned mesh. Coverage is the fraction of points within distance $\tau$ of the mesh,
\begin{equation}
\operatorname{Cov}(P,M_k;\tau)=
\frac{|\{i:d_i\leq\tau\}|}{N}.
\label{eq:coverage}
\end{equation}
The distances $d_i$ localize regions of poor fit, while the rendered views allow the model to assess parts outside the scan.

When a check fails, the agent generates textual feedback~\citep{selfrefine} identifying the affected parts and explaining what to change. We denote image and mesh feedback by $\mathcal F_k^{\mathrm{img}}$ and $\mathcal F_k^{\mathrm{3D}}$, respectively. The agent revisits the earliest stage at which the discrepancy appears (Fig.~\ref{fig:pipeline}). If $h_k$ conflicts with the scan, it revises the description and regenerates the image and mesh. If the error first appears in the image, it retains $h_k$ and edits the image before 3D generation. If only $M_k$ fails verification, it retains $h_k$ and $J_k$, updates the 3D constraints in the affected region, and regenerates the mesh.

The agent repeats verification after each revision until the candidate passes or reaches the revision limit.

\section{Experiments}
\label{sec:experiments}

\subsection{Experimental Setup}
\label{sec:setup}
\begin{figure*}[t]
\centering
\includegraphics[width=\textwidth]{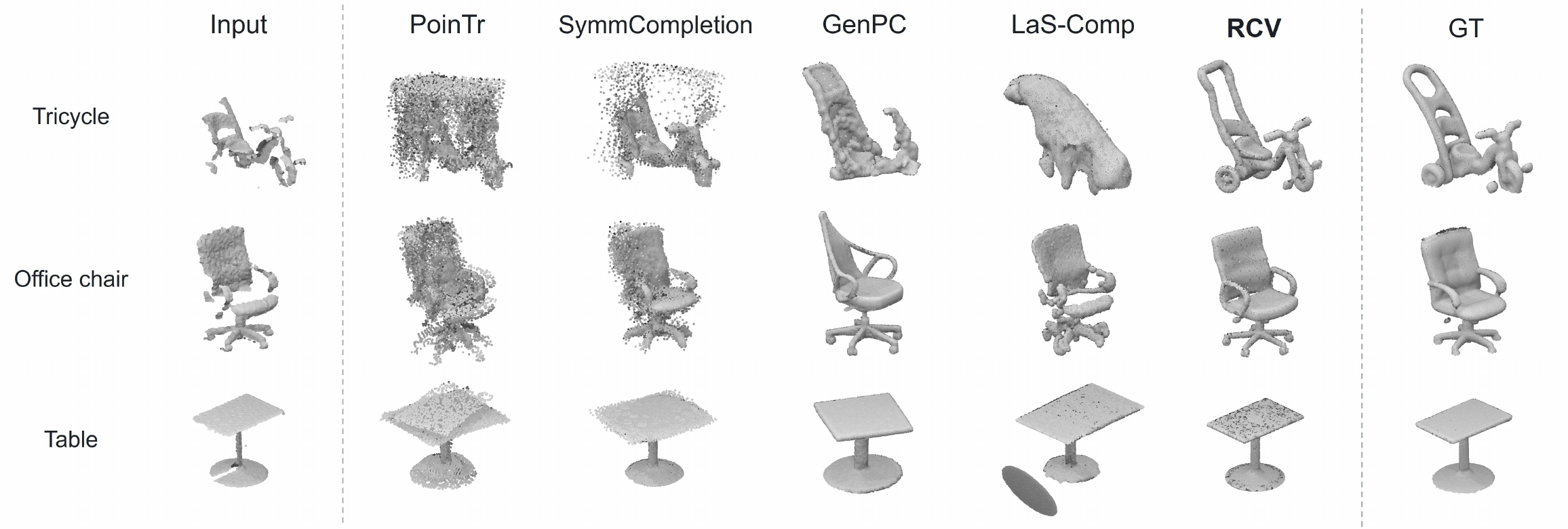}
\caption{\textbf{Single-view completion on Redwood.} Each row shows the masked depth observation, predictions from five methods, and the complete reference (GT). The input reveals only part of the push handle, the armrests, or the pedestal base.}
\label{fig:redwood}
\end{figure*}

\begin{table*}[t]
\centering
\definecolor{snPink}{HTML}{F9DADE}
\definecolor{snCream}{HTML}{FFF0D7}
\setlength{\fboxsep}{0.42pt}
\newcommand{\snFirst}[1]{\colorbox{snPink}{\textbf{#1}}}
\newcommand{\snSecond}[1]{\colorbox{snCream}{#1}}
\caption[Completion fidelity on ScanNet]{\textbf{Fidelity to the observed surface on ScanNet}~\citep{scannet}. Each of the 12 categories contains 10 objects (120 in total). For nearest-neighbor distances $d$ from input to prediction, UCD $=10^4\,\mathrm{mean}(d^2)$ and UHD $=10^2\max d$~\citep{lascomp}. We use 2,048 points per set. Tied scores share a rank. Colors follow Table~\ref{tab:redwood}.}
\label{tab:scannet}
\setlength{\tabcolsep}{2.4pt}
\renewcommand{\arraystretch}{0.99}
\setlength{\aboverulesep}{1.35pt}
\setlength{\belowrulesep}{1.35pt}
\small
\resizebox{\textwidth}{!}{%
\begin{tabular}{@{\hspace{2pt}}l|*{12}{c}|c@{\hspace{2pt}}}
\toprule
\textbf{UCD}$\downarrow$\,/\,\textbf{UHD}$\downarrow$ & \textit{Chair} & \textit{Table} & \textit{Cabinet} & \textit{Bed} & \textit{Sofa} & \textit{Shelf} & \textit{Desk} & \textit{Fridge} & \textit{Toilet} & \textit{Sink} & \textit{Tub} & \textit{Other} & \textit{Mean} \\
\midrule
PCN & 9.5/8.2 & 4.7/6.3 & 5.9/5.2 & 8.4/6.4 & 6.2/6.1 & 5.9/7.3 & 9.3/9.4 & 3.9/4.9 & 5.8/6.7 & 6.3/7.6 & 3.6/5.3 & 8.8/7.8 & 6.53/6.77 \\
PoinTr & \snFirst{4.0}/\snFirst{3.3} & 1.5/\snFirst{2.0} & 2.9/2.8 & 3.9/3.2 & 2.5/2.7 & \snFirst{2.8}/\snFirst{2.8} & 3.8/3.3 & 2.5/2.6 & 2.9/\snSecond{2.8} & 3.5/3.1 & 1.6/\snSecond{2.2} & 2.9/2.8 & 2.90/2.80 \\
SymmCompletion & 4.6/4.4 & \snFirst{1.1}/2.5 & 3.0/3.9 & 3.0/3.4 & 2.3/3.6 & \snSecond{3.0}/3.7 & 4.1/3.7 & 2.1/2.6 & \snFirst{2.5}/3.2 & 3.5/3.3 & 1.8/3.0 & 2.6/3.6 & 2.80/3.41 \\
GenPC & 13.1/24.6 & 1.4/5.6 & 2.3/8.3 & 3.6/9.1 & 6.0/14.8 & \snSecond{3.0}/9.3 & 4.5/12.9 & \snSecond{1.9}/8.7 & 16.0/21.1 & 12.4/18.5 & 4.3/13.7 & 3.5/9.0 & 6.00/12.97 \\
LaS-Comp & \snSecond{4.3}/\snSecond{3.5} & 2.4/2.6 & \snSecond{1.6}/\snFirst{2.2} & \snSecond{2.7}/\snFirst{2.8} & \snFirst{1.9}/\snFirst{2.3} & \snSecond{3.0}/\snSecond{2.9} & \snFirst{3.3}/\snSecond{3.1} & 2.1/\snSecond{2.4} & \snSecond{2.6}/\snFirst{2.7} & \snFirst{3.0}/\snSecond{2.9} & \snSecond{1.4}/\snFirst{2.0} & \snSecond{2.2}/\snSecond{2.6} & \snSecond{2.54}/\snFirst{2.67} \\
\midrule
\method{} & 4.9/4.4 & \snSecond{1.3}/\snSecond{2.4} & \snFirst{1.1}/\snSecond{2.6} & \snFirst{2.6}/\snSecond{2.9} & \snSecond{2.1}/\snSecond{2.6} & \snFirst{2.8}/3.2 & \snSecond{3.7}/\snFirst{2.9} & \snFirst{1.8}/\snFirst{2.0} & \snSecond{2.6}/3.3 & \snSecond{3.1}/\snFirst{2.8} & \snFirst{1.2}/\snSecond{2.2} & \snFirst{1.5}/\snFirst{2.0} & \snFirst{2.39}/\snSecond{2.78} \\
\bottomrule
\end{tabular}%
}
\end{table*}

\para{Datasets.}
Following \citet{lascomp}, we evaluate ten Redwood objects~\citep{redwood}, each represented by one masked depth frame from SDS-Complete~\citep{sdscomplete}. Omni-Comp~\citep{lascomp} contains ten objects each from Redwood, YCB, and a synthetic collection. Two single scans, two random crops, and two isolated semantic parts per object yield 180 inputs, 60 per missing pattern. We also evaluate 120 ScanNet object crops~\citep{scannet} without complete references, ten per category across 12 categories. For one-to-many completion, we select 30 partial point clouds from PCN~\citep{pcn} and 30 from Omni-Comp (Sec.~\ref{sec:modes}).

\para{Metrics.}
On Redwood and Omni-Comp, we compute Chamfer distance (CD) and approximate Earth Mover's distance (EMD) on 16,384 points per shape~\citep{genpc,lascomp}. The ablations also report density-aware Chamfer distance (DCD)~\citep{wu_dcd}. On ScanNet, we measure unidirectional Chamfer and Hausdorff distances (UCD and UHD) from each scan to its completion. For one-to-many completion, we use minimum matching distance (MMD) and total mutual difference (TMD) as defined in LaS-Comp~\citep{lascomp}.

\para{Baselines.}
Our supervised end-to-end baselines are PCN~\citep{pcn}, PoinTr~\citep{pointr}, and SymmCompletion~\citep{symmcompletion}, all evaluated with PCN-trained weights and identical 2,048-point inputs. We also compare with two zero-shot methods, GenPC~\citep{genpc} and LaS-Comp~\citep{lascomp}. We rerun both methods on Redwood and ScanNet using their publicly released weights and evaluate the resulting predictions. We run both methods on all 180 Omni-Comp inputs. Our GenPC variant uses a category prompt, Qwen-Image-Edit 2509, and TRELLIS.2 without score distillation. LaS-Comp uses the released prompts and TRELLIS-text-xlarge. For one-to-many completion, we use chair checkpoints for \citet{multimodal} and PVD~\citep{pvd}, a multi-category checkpoint for ShapeFormer~\citep{shapeformer}, and the released text prompts for LaS-Comp.

\begin{figure*}[t]
\centering
\includegraphics[width=\textwidth]{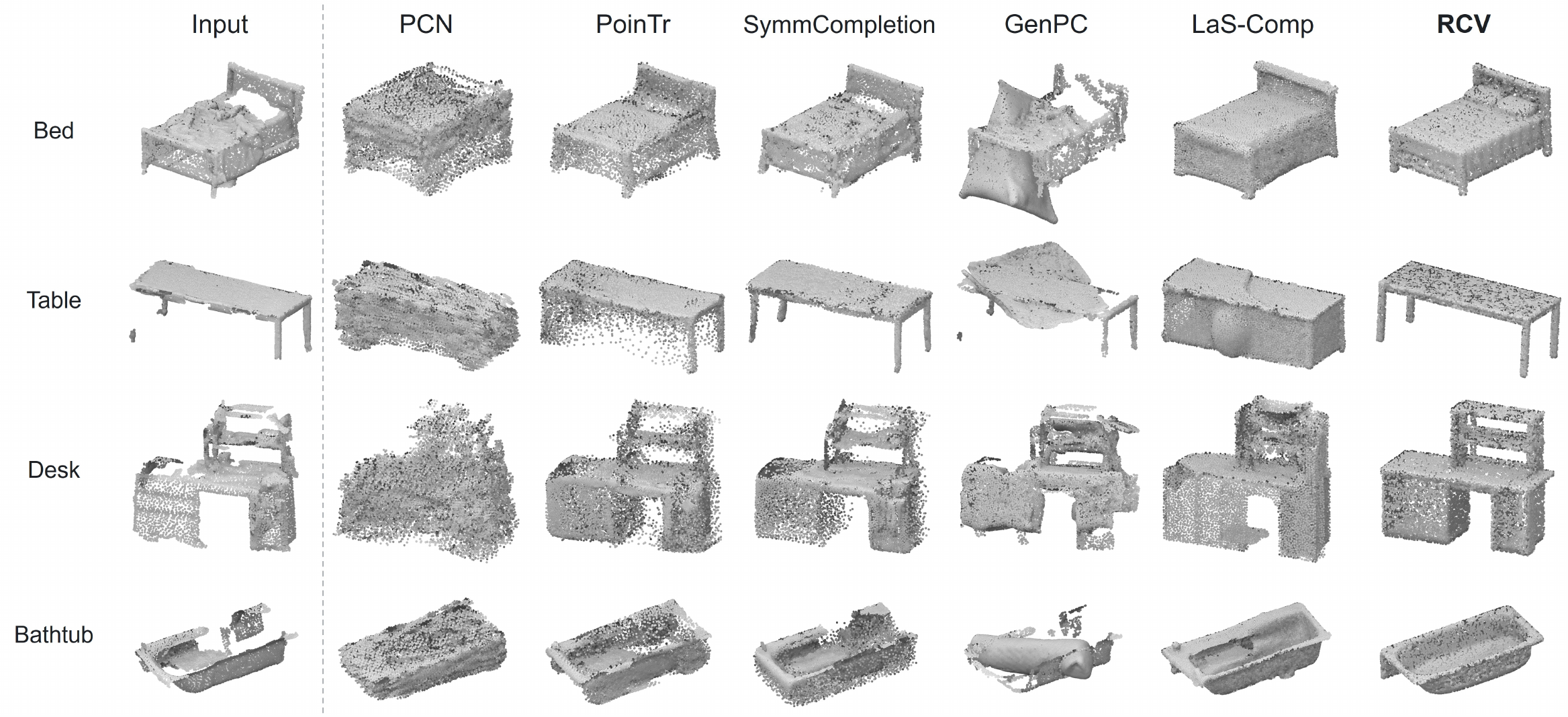}
\caption{\textbf{Completion of ScanNet objects.} Each row shows the input and predictions from the same viewpoint. We render 16,384 points per prediction and use 2,048 points for evaluation. The table in the second row illustrates the ambiguity of the unobserved space beneath the tabletop.}
\label{fig:scannet_main}
\end{figure*}

\para{Implementation details.}
We run TRELLIS.2-4B~\citep{trellis2} at resolution 512 with seed 42 on one NVIDIA GeForce RTX 4090 (PyTorch 2.7, CUDA 12.6). For the comparisons in Tables~\ref{tab:redwood}--\ref{tab:omni}, \method{} and all baselines produce one completion per input ($K=1$). We use $K=3$ only for one-to-many completion (Sec.~\ref{sec:modes}). \method{} renders $V=4$ orthographic views and allows up to two revisions per hypothesis. Let $L$ be the longest side of the input bounding box. Of 432 initial alignments, we refine the eight with the smallest residuals using ICP with a Huber threshold of $0.05L$. We require $\operatorname{Cov}(P,M_k;0.02L)\geq 0.8$ (Eq.~\eqref{eq:coverage}). We approximate EMD with 50 auction iterations and $\epsilon=0.005$.

We use GPT6.1sol for reasoning and verification and GPT Image 1.5 for image synthesis. We fine-tune the sparse structure generator on 10,000 shapes drawn from the TRELLIS.2 training set~\citep{trellis2}. We train for 10,000 steps using AdamW with a learning rate of $10^{-4}$, an effective batch size of 16, and a LoRA rank of 16. In Eq.~\eqref{eq:observed}, we set $\lambda=0.1$ and use a $3\times3\times3$ neighborhood centered on $v$.

\subsection{Comparison with Existing Methods}
\label{sec:ex_ambiguity}

\para{Single-view completion on Redwood.}
Across the ten objects in Table~\ref{tab:redwood}, \method{} achieves the lowest mean CD (1.535) and EMD (2.343), reducing the two errors by 13.6\% and 22.0\% relative to SymmCompletion. The improvement is more consistent in EMD, for which \method{} ranks first on seven objects, compared with four for CD.

Figure~\ref{fig:redwood} illustrates how \method{} recovers thin supports and the open space between them. On the office chair, it separates the armrests from the seat and reconstructs the radial base, reducing EMD from 3.66 to 1.89 compared with SymmCompletion. On the tricycle, \method{} preserves the opening in the push handle but overestimates its height. Here \method{} has lower EMD than SymmCompletion (2.33 vs.\ 3.04) but higher CD (1.54 vs.\ 1.33).

\begin{figure*}[t]
\centering
\includegraphics[width=\textwidth]{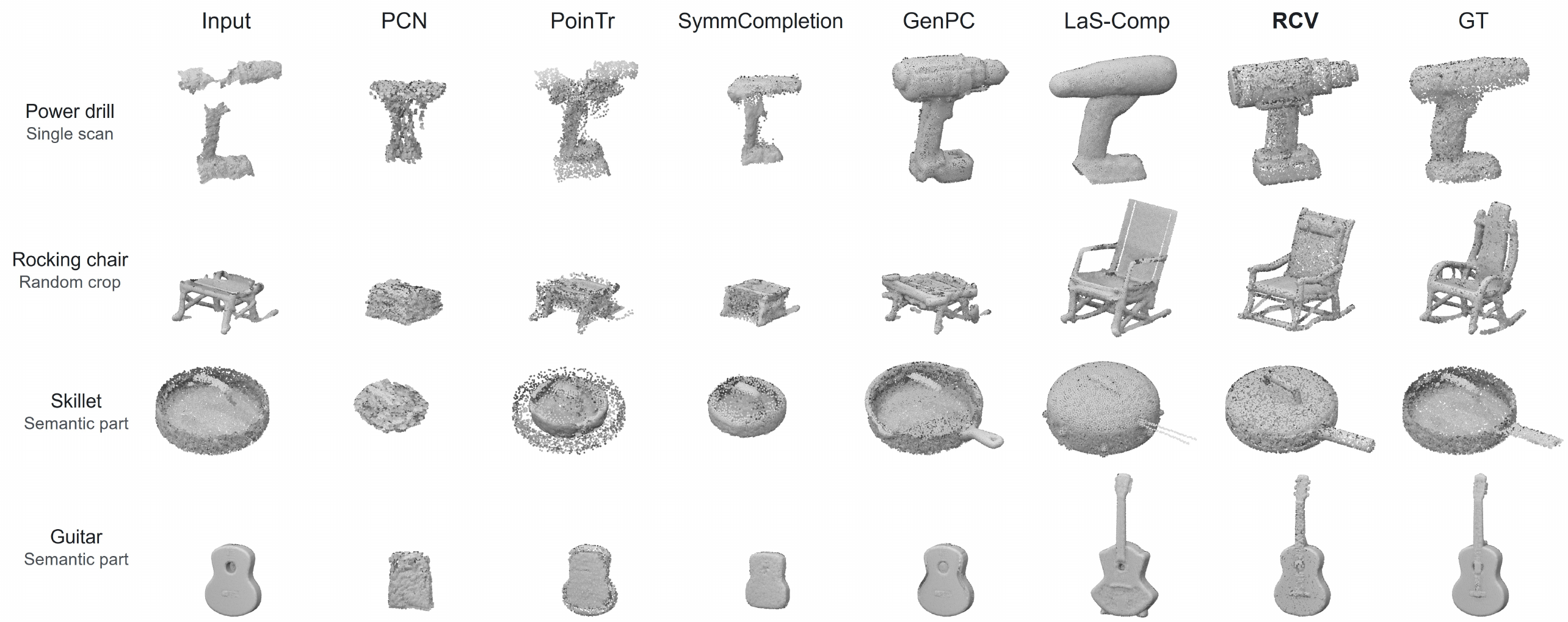}
\caption{\textbf{Completion across missing patterns on Omni-Comp.} From top to bottom, the inputs are a single scan of a drill, a random crop of a rocking chair, the body of a skillet, and the body of a guitar. We use the same viewpoint and scale within each row. GT denotes the complete reference.}
\label{fig:omni}
\end{figure*}

\para{Fidelity to real scans on ScanNet.}
\label{sec:scan_control}
Across the 120 ScanNet objects in Table~\ref{tab:scannet}, \method{} ranks first in mean UCD (2.39) and second in mean UHD (2.78). It achieves the lowest UCD in six of the twelve categories, including a tie on shelves. Compared with LaS-Comp (2.54 UCD and 2.67 UHD), \method{} fits the observed surface more closely on average, although its mean UHD is higher.

In Fig.~\ref{fig:scannet_main}, only fragments of the table legs are visible. \method{} extends these fragments into separate legs and preserves the open space beneath the tabletop. It also reconstructs the shelves above the desk and the continuous rim of the bathtub from incomplete observations. These examples show that \method{} can recover coherent support structures and boundaries even from fragmented scans. Without complete references, UCD and UHD cannot establish the accuracy of the unseen surfaces.

\begin{table}[tb]
\centering
\definecolor{omPink}{HTML}{F9DADE}
\definecolor{omCream}{HTML}{FFF0D7}
\setlength{\fboxsep}{0.48pt}
\newcommand{\omFirst}[1]{\colorbox{omPink}{\textbf{#1}}}
\newcommand{\omSecond}[1]{\colorbox{omCream}{#1}}
\caption{\textbf{Completion accuracy on Omni-Comp}~\citep{lascomp}. Each entry gives CD and approximate EMD, both scaled by 100. We average the unrounded scores over 60 inputs per pattern and 180 overall. Colors follow Table~\ref{tab:redwood}.}
\label{tab:omni}
\footnotesize
\setlength{\tabcolsep}{1.6pt}
\renewcommand{\arraystretch}{1.12}
\begin{tabular*}{\columnwidth}{@{\extracolsep{\fill}}l|ccc|c@{}}
\toprule
CD$\downarrow$\,/\,EMD$\downarrow$ & Scan & Crop & Part & Mean \\
\midrule
PCN & 7.46/8.27 & 9.12/8.25 & 9.31/8.07 & 8.63/8.20 \\
PoinTr & 5.06/6.52 & 6.34/5.98 & 6.68/6.11 & 6.02/6.20 \\
SymmCompletion & 6.55/6.68 & 8.12/6.19 & 8.54/6.46 & 7.74/6.44 \\
GenPC & 5.54/8.06 & 5.01/5.24 & 5.59/6.14 & 5.38/6.48 \\
LaS-Comp & \omSecond{2.48}/\omSecond{3.89} & \omSecond{2.40}/\omSecond{3.92} & \omSecond{3.24}/\omSecond{4.83} & \omSecond{2.71}/\omSecond{4.21} \\
\midrule
\method{} & \omFirst{2.20}/\omFirst{3.75} & \omFirst{2.04}/\omFirst{3.62} & \omFirst{2.07}/\omFirst{3.70} & \omFirst{2.10}/\omFirst{3.69} \\
\bottomrule
\end{tabular*}
\end{table}

\para{Missing patterns on Omni-Comp.}
\method{} achieves the lowest mean CD and EMD under all three missing patterns (Table~\ref{tab:omni}). Across 180 inputs, the reductions relative to LaS-Comp are 22.4\% in CD and 12.4\% in EMD. The reduction in CD grows from 11.6\% for single scans to 15.1\% for random crops and 36.0\% for isolated semantic parts. The latter setting also yields the largest reduction in EMD (23.2\%). Thus, \method{} has its clearest advantage when it must infer the overall shape from a single visible part.

Given only the guitar body in Fig.~\ref{fig:omni}, \method{} recovers the neck and its position, yielding a CD of 0.40 compared with 0.76 for LaS-Comp and 2.66 for GenPC. The skillet body provides less information about which parts are missing. \method{} recovers the handle but adds a lid absent from the reference, resulting in a higher CD than GenPC (1.86 vs.\ 0.89).

\begin{figure*}[!tp]
\centering
\includegraphics[width=\textwidth]{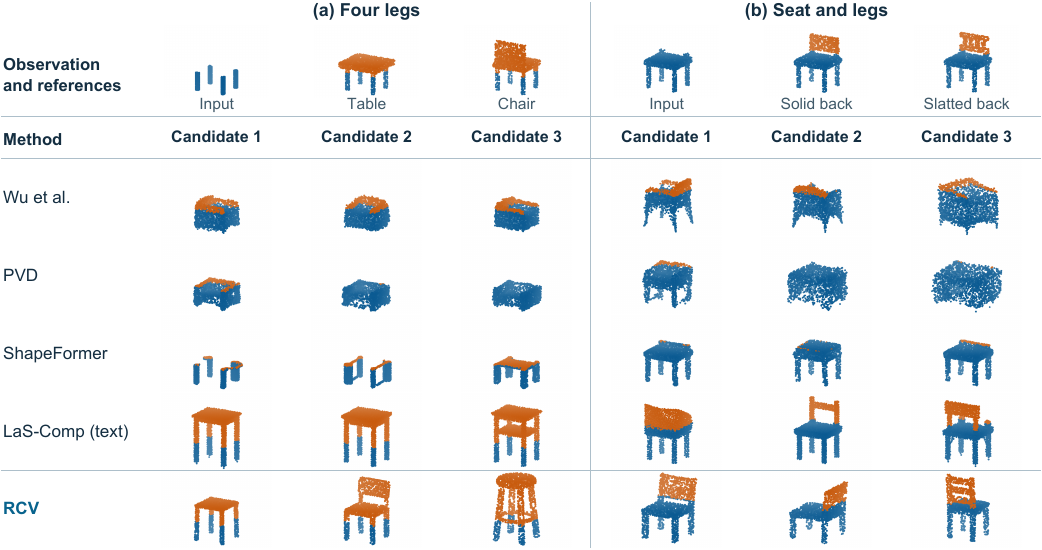}
\caption{\textbf{Three completions of each ambiguous input.} The top row shows the observation and two reference shapes. Blue and orange mark points below and above the cut plane. In (a), four legs admit both a table and a chair. In (b), the seat constrains the position of the backrest but leaves its design open.}
\label{fig:structures}
\end{figure*}

\subsection{One-to-Many Completion}
\label{sec:modes}
\begin{table}[!ht]
\centering
\definecolor{divPink}{HTML}{F9DADE}
\definecolor{divCream}{HTML}{FFF0D7}
\setlength{\fboxsep}{0.48pt}
\newcommand{\divBest}[1]{\colorbox{divPink}{\textbf{#1}}}
\newcommand{\divNext}[1]{\colorbox{divCream}{#1}}
\caption{\textbf{One-to-many completion.} We report overall MMD and TMD for 60 inputs, 30 each from PCN and Omni-Comp. Each method generates three completions per input. Colors follow Table~\ref{tab:redwood}.}
\label{tab:diversity}
\footnotesize
\renewcommand{\arraystretch}{1.08}
\begin{tabular*}{\columnwidth}{@{\extracolsep{\fill}}lcc@{}}
\toprule
Method & MMD$\downarrow$ & TMD$\uparrow$ \\
\midrule
Wu et al. & 11.95 & \divNext{8.67} \\
PVD & 11.55 & 7.95 \\
ShapeFormer & 10.56 & 4.69 \\
LaS-Comp (text) & \divNext{7.79} & 6.54 \\
\midrule
\method{} & \divBest{5.95} & \divBest{8.71} \\
\bottomrule
\end{tabular*}
\end{table}

\para{Evaluation protocol.}
Each method generates three completions per input ($K=3$), yielding 180 predictions per method. We evaluate all three candidates and report both MMD and TMD over the combined set of 60 inputs from PCN and Omni-Comp. We sample 2,048 points per aligned prediction and normalize distances by the diagonal of the input bounding box before scaling by 100~\citep{lascomp}.

\begin{figure*}[!tp]
\centering
\includegraphics[width=\textwidth]{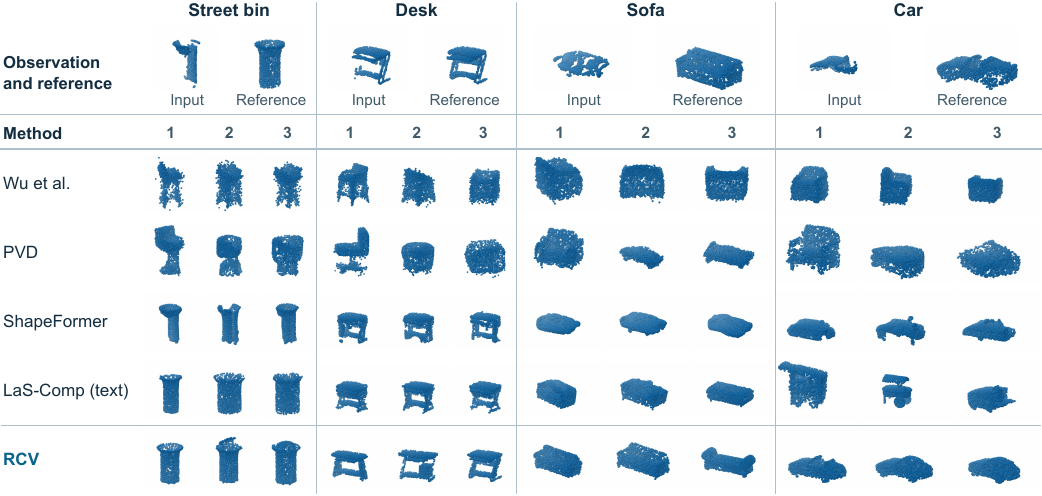}
\caption{\textbf{One-to-many completion on Redwood scans.} Each group shows the partial scan, its reference shape, and three completions per method. The three columns index candidates without ranking them by distance to the reference.}
\label{fig:div_scans}
\end{figure*}

\para{Quantitative comparison.}
Among the methods in Table~\ref{tab:diversity}, \method{} achieves the lowest MMD (5.95) and the highest TMD (8.71). Relative to LaS-Comp, \method{} reduces MMD by 23.6\% and increases TMD by 33.2\%. \method{} and \citet{multimodal} yield similar diversity (TMD of 8.71 and 8.67, respectively), yet the MMD of \method{} is 50.2\% lower. Across the 60 inputs, \method{} thus combines close agreement with the reference set and considerable structural variation among completions of the same scan.

\begin{figure*}[!tp]
\centering
\includegraphics[width=\textwidth]{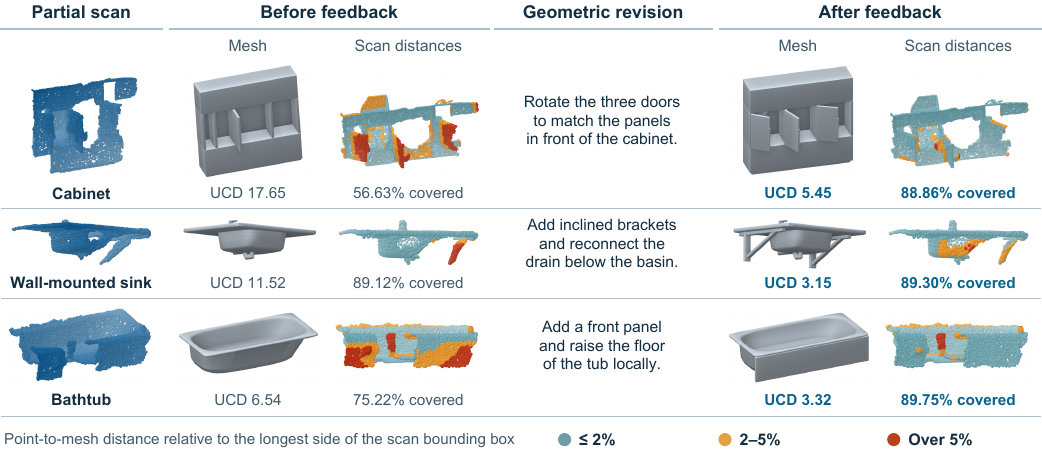}
\caption{\textbf{Geometric feedback on ScanNet.} For each mesh, we color the observed points by their distance to the surface. Coverage is the fraction within $0.02L$ of the mesh. The middle column describes the edit prompted by the discrepancies in the initial reconstruction.}
\label{fig:feedback_mesh}
\end{figure*}

\para{Qualitative comparison.}
Figure~\ref{fig:structures} illustrates diversity across object categories and within a single category. Given only four legs, \method{} produces a table, a chair, and a stool with lower braces (Fig.~\ref{fig:structures}(a)). Once the seat is visible, all three completions are chairs (Fig.~\ref{fig:structures}(b)). The first has a solid backrest, the third has horizontal slats, and the second places the backrest along a different edge of the seat.

On the Redwood scans in Fig.~\ref{fig:div_scans}, the variation concentrates in the partially observed regions. The street bins share a cylindrical body but differ around the rim. The desks retain the observed top and vary in the supports beneath it. For the sofa, ShapeFormer produces three similar low profiles. The three \method{} completions vary in the height and shape of the backrest and armrests, with raised arms and a low back in the third. These examples show that \method{} can vary the structure of missing parts even when the scan largely determines the object category. For the scans shown in Fig.~\ref{fig:div_scans}, a single reference per scan cannot capture all plausible designs.

\subsection{Visual Analysis of 3D Feedback}
\label{sec:visual_feedback}
We examine how \method{} uses feedback to correct implausible part arrangements and improve the fit to the scan. The agent compares multiview renderings with the observed geometry and uses point-to-mesh distances to locate discrepancies. Its textual feedback identifies the affected parts and describes how to revise them (Sec.~\ref{sec:controller}).

\begingroup
\interlinepenalty=10000
\para{Feedback on real-world scans.}
For the ScanNet cabinet in Fig.~\ref{fig:feedback_mesh}, clusters of red points lie in front of the partitions in the initial mesh. Orienting the three doors to match the observed panels reduces UCD from 17.65 to 5.45 and raises coverage from 56.63\% to 88.86\%. For the bathtub, points below the rim reveal a missing front panel. After \method{} adds the panel and locally raises the tub floor, UCD falls from 6.54 to 3.32.\par
\endgroup

\begin{figure*}[!tp]
\centering
\includegraphics[width=\textwidth]{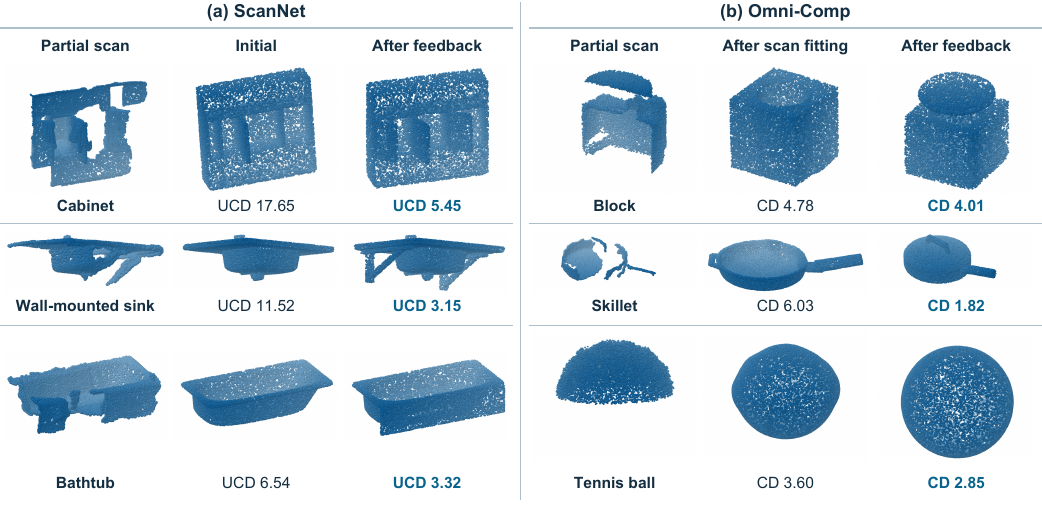}
\caption{\textbf{Point clouds before and after feedback.} (a) ScanNet examples from Fig.~\ref{fig:feedback_mesh}, with UCD measured against the partial scan. (b) Omni-Comp examples comparing the fitted and revised shapes using CD to the complete reference. Each triplet shares a viewpoint and scale.}
\label{fig:feedback_points}
\end{figure*}

The initial sink mesh covers 89.12\% of the scan, yet the red points beneath the basin trace a missing support. After \method{} adds inclined brackets and reconnects the drain, UCD falls from 11.52 to 3.15 while coverage rises by only 0.18 percentage points. This example shows how a local structural error can persist even when overall coverage is high. Figure~\ref{fig:feedback_points}(a) compares the initial and revised point clouds for all three scans.

\para{Feedback on Omni-Comp.}
Figure~\ref{fig:feedback_points}(b) isolates the effect of revising meshes already fitted to the scans. We measure CD against the complete reference. The largest improvement among these examples occurs for the skillet. Correcting the proportions of the pan and the orientation of its handle reduces CD by 69.8\%, from 6.03 to 1.82. Recovering the raised feature on the block and fitting a sphere to the visible half of the tennis ball reduce CD by 16.1\% and 20.8\%, respectively.

\subsection{User Study}
\label{sec:user_study}
Distances to a partial scan cannot establish whether the missing parts are plausible. We therefore compared completions in a blinded user study.

\para{Evaluation protocol.}
Each of 98 participants evaluated 27 pairs of completions alongside the input scan. We hid the method names and randomized the presentation order. Participants could rotate the models and zoom in or out. The 2,646 comparisons covered ScanNet (1,176) and Omni-Comp (1,470). Participants judged overall preference, structural plausibility, and local agreement with the scan. For each criterion, the final \method{} mesh received 1 point for a win, 0.5 for a tie, and 0 for a loss. We excluded abstentions and averaged scores first per input, then per object, weighting objects equally.

\begin{table}[tb]
\centering
\caption{\textbf{Preference for \method{} (\%).} The first three rows compare methods on ScanNet. The last compares final and initial meshes on Omni-Comp. A score of 50\% indicates equal preference.}
\label{tab:user_preference}
\footnotesize
\setlength{\tabcolsep}{1.3pt}
\renewcommand{\arraystretch}{1.08}
\begin{tabular*}{\columnwidth}{@{\extracolsep{\fill}}lcccc@{}}
\toprule
Compared with & Objects & Overall & Structure & Local fit \\
\midrule
LaS-Comp & 22/24 & \textbf{81.4} & 77.7 & 72.0 \\
GenPC & 23/24 & \textbf{100.0} & 100.0 & 96.4 \\
PoinTr & 24/24 & \textbf{99.2} & 95.8 & 94.8 \\
\midrule
Initial \method{} & 30/30 & 54.1 & 52.4 & 52.2 \\
\bottomrule
\end{tabular*}
\end{table}

\para{Comparison with existing methods.}
On a subset of 24 ScanNet objects, participants favored \method{} over each baseline on all three criteria (Table~\ref{tab:user_preference}). Against LaS-Comp, \method{} scored 81.4\% overall and 77.7\% for structural plausibility, despite LaS-Comp's lower mean UHD on the full benchmark (Table~\ref{tab:scannet}). For example, Fig.~\ref{fig:scannet_main} shows how \method{} preserves the open space beneath the tabletop even when only fragments of the legs are visible.

\begin{table}[tb]
\centering
\caption{\textbf{Preference for the final \method{} mesh on Omni-Comp (\%).} The second column counts inputs with at least one valid overall judgment. Tie rates use all 490 comparisons per pattern, including abstentions.}
\label{tab:user_feedback}
\footnotesize
\setlength{\tabcolsep}{1.1pt}
\renewcommand{\arraystretch}{1.08}
\begin{tabular*}{\columnwidth}{@{\extracolsep{\fill}}lccccc@{}}
\toprule
Pattern & Inputs & Overall & Structure & Local fit & Ties \\
\midrule
Single scan & 42/60 & \textbf{59.6} & \textbf{58.6} & \textbf{60.0} & 72.9 \\
Random crop & 47/60 & 50.9 & 48.7 & 48.8 & 74.3 \\
Semantic part & 48/60 & 51.7 & 51.3 & 48.3 & 68.6 \\
\midrule
All & 137/180 & 54.1 & 52.4 & 52.2 & 71.9 \\
\bottomrule
\end{tabular*}
\end{table}

\para{Effect of feedback.}
Of 180 Omni-Comp inputs, 138 were shown and 137 received at least one valid overall rating. Of 1,470 comparisons, 1,057 were ties (71.9\%) and 42 were abstentions. Among the 371 comparisons with a clear preference, 231 (62.3\%) favored the final mesh. The object-weighted preference score was 54.1\% (exploratory 95\% interval, 49.1--60.2\%), with the highest score for single scans (59.6\%, Table~\ref{tab:user_feedback}).

In a post hoc analysis, we examined ten inputs marked in the user study as having undergone structural revisions. Of 98 judgments on these inputs, 91 favored the final mesh and seven were ties. These examples suggest that correcting visible errors in part placement or proportions can improve perceived quality.

\subsection{Ablation Studies on Omni-Comp}
\label{sec:ex_feedback}
\begin{table}[tb]
\centering
\definecolor{abPink}{HTML}{F9DADE}
\definecolor{abCream}{HTML}{FFF0D7}
\setlength{\fboxsep}{0.48pt}
\newcommand{\abFirst}[1]{\colorbox{abPink}{\textbf{#1}}}
\newcommand{\abSecond}[1]{\colorbox{abCream}{#1}}

\caption{\textbf{Multimodal conditioning on Omni-Comp.} We average both distances over successfully decoded shapes with feedback disabled. Colors follow Table~\ref{tab:redwood}.}
\label{tab:ablate_inputs}

\footnotesize
\setlength{\tabcolsep}{2.5pt}
\renewcommand{\arraystretch}{1.07}
\begin{tabular*}{\columnwidth}
{@{\extracolsep{\fill}}l|cc@{}}
\toprule
Active inputs & CD ($\times 100$)$\downarrow$ & DCD$\downarrow$ \\
\midrule
None & 22.506 & 0.9981 \\
$P$ & 8.618 & 0.8220 \\
$h_k$ & 22.297 & 0.9972 \\
$J_k$ & 17.030 & 0.9839 \\
$P+h_k$ & 4.605 & \abSecond{0.7213} \\
$P+J_k$ & \abSecond{4.532} & 0.7228 \\
$h_k+J_k$ & 11.206 & 0.8847 \\
\midrule
$P+h_k+J_k$ & \abFirst{4.223} & \abFirst{0.7120} \\
\bottomrule
\end{tabular*}
\end{table}
We measure CD and DCD on shapes decoded from predicted occupancy grids when varying the input modalities and on \method{} meshes when evaluating 3D feedback.

\para{Multimodal conditioning.}
With feedback disabled, we evaluate all eight combinations of the partial point cloud $P$, the description of the missing parts $h_k$, and the verified RGB image $J_k$ (Table~\ref{tab:ablate_inputs}). The point cloud alone yields lower errors than text and image combined, underscoring the importance of directly conditioning on the observed geometry. Adding either cue to $P$ nearly halves CD and also lowers DCD. The description specifies which parts are missing and how they are arranged, while the image depicts their shapes and proportions. Using both cues together with $P$ yields the lowest CD and DCD, reducing them by 51.0\% and 13.4\%, respectively, relative to $P$ alone.

\begin{table}[tb]
\centering
\definecolor{fbPink}{HTML}{F9DADE}
\definecolor{fbCream}{HTML}{FFF0D7}
\setlength{\fboxsep}{0.48pt}
\newcommand{\fbFirst}[1]{\colorbox{fbPink}{\textbf{#1}}}
\newcommand{\fbSecond}[1]{\colorbox{fbCream}{#1}}

\caption{\textbf{3D feedback on Omni-Comp.} Each missing pattern comprises 60 inputs. We report means over the same 180 inputs at all three stages. CD is scaled by 100. Colors follow Table~\ref{tab:redwood}.}
\label{tab:ablate_feedback}

\footnotesize
\setlength{\tabcolsep}{1.5pt}
\renewcommand{\arraystretch}{1.07}
\begin{tabular*}{\columnwidth}
{@{\extracolsep{\fill}}ll|ccc|c@{}}
\toprule
Metric & Stage & Scan & Crop & Part & Mean \\
\midrule
CD$\downarrow$ & Initial & 2.698 & 2.592 & 2.598 & 2.629 \\
 & Scan fit & \fbSecond{2.356} & \fbSecond{2.182} & \fbSecond{2.344} & \fbSecond{2.294} \\
 & Final & \fbFirst{2.197} & \fbFirst{2.040} & \fbFirst{2.073} & \fbFirst{2.103} \\
\midrule
DCD$\downarrow$ & Initial & 0.7333 & 0.7261 & 0.7305 & 0.7300 \\
 & Scan fit & \fbSecond{0.6961} & \fbSecond{0.6722} & \fbSecond{0.6830} & \fbSecond{0.6838} \\
 & Final & \fbFirst{0.6911} & \fbFirst{0.6680} & \fbFirst{0.6752} & \fbFirst{0.6781} \\
\bottomrule
\end{tabular*}
\end{table}
\begingroup
\interlinepenalty=10000
\para{Effect of 3D feedback.}
\label{sec:feedback_analysis}
We hold $(P,h_k,J_k)$ fixed across the three stages in Table~\ref{tab:ablate_feedback}. We evaluate the raw mesh before registration (\emph{Initial}), the mesh registered to the scan by rotation, translation, and uniform scaling (\emph{Scan fit}), and the mesh after feedback-driven revision (\emph{Final}).\par
\endgroup

Registration reduces mean CD from 2.629 to 2.294 and mean DCD from 0.7300 to 0.6838. After registration, \method{} reexamines 54 of the 180 inputs (30\%) and retains the revised mesh in all 54 cases. Averaged over all 180 inputs, feedback further reduces CD by 8.3\% and DCD by 0.8\% relative to the registered meshes. Both errors decrease at each stage under all three missing patterns. The largest improvement from feedback is observed when only a single semantic part is visible.

Together, the two stages reduce mean CD by 20.0\% and mean DCD by 7.1\% relative to the initial meshes. CD decreases for 153 of the 180 inputs (85\%), increases for 26, and remains unchanged for one. A closer fit to a noisy or incomplete scan can still increase the error relative to the complete shape.

\section{Conclusion}
\label{sec:conclusion}
We presented \emph{Reason, Complete, Verify} (\method), a feedback-driven agent for one-to-many point cloud completion. Given multiple views of a partial point cloud, a multimodal language model proposes alternative descriptions of the missing structure. For each description, \method{} synthesizes an image of the complete object. We fine-tune the sparse structure generator of TRELLIS.2 to condition jointly on the point cloud, description, and image. The agent checks each image and mesh for structural plausibility and consistency with the scan. These checks guide revisions to the description, image, or 3D geometry of each candidate independently.

Across the evaluated benchmarks, \method{} improves completion accuracy overall and generates structurally distinct shapes from the same scan. Ablations on Omni-Comp show that text and images provide complementary information about missing parts and that feedback further improves accuracy after fitting the mesh to the scan. A single reference shape can penalize plausible alternatives in unobserved regions. Future work will explore how to evaluate the structural plausibility and diversity of completions when few references are available.

\end{document}